\documentclass[10pt,twocolumn,letterpaper]{article}

\usepackage[top=0.72in,bottom=0.75in,left=0.65in,right=0.65in,columnsep=0.25in]{geometry}
\usepackage[T1]{fontenc}
\usepackage[utf8]{inputenc}
\usepackage{times}
\usepackage{microtype}
\usepackage{amsmath,amssymb}
\usepackage{booktabs}
\usepackage{array}
\usepackage{xcolor}
\usepackage{graphicx}
\usepackage{tikz}
\usetikzlibrary{arrows.meta,positioning,shapes.geometric,fit,calc}
\usepackage{pgfplots}
\pgfplotsset{compat=1.18}
\usepackage{hyperref}
\usepackage{enumitem}
\usepackage{caption}
\usepackage{placeins}

\newif\ifblind
\blindfalse 

\hypersetup{
  colorlinks=true,
  linkcolor=blue!55!black,
  citecolor=blue!55!black,
  urlcolor=blue!55!black,
  pdftitle={What Matters When Distilling a Chest X-Ray Foundation Model into an Efficient Student? A Controlled Study under Teacher-Familiar and Teacher-Unseen Cohorts},
  pdfauthor={\ifblind Anonymous Authors\else Muhammad Awais Tariq, Tehseen Zia, Iqrar Abbas\fi}
}

\title{\Large\textbf{What Matters When Distilling a Chest X-Ray Foundation Model into Compact Students? Transformer-to-Mamba and Transformer-to-CNN Distillation under Teacher-Familiar and Unseen Cohorts}}

\ifblind
\author{Anonymous Authors \\ Paper under double-blind review}
\else
\author{
  Muhammad Awais Tariq \qquad Tehseen Zia \qquad Iqrar Abbas \\
  Department of Computer Science, COMSATS University Islamabad, Islamabad, Pakistan \\
  {\small\texttt{iammawaistariq@gmail.com} \quad \texttt{tehseen.zia@comsats.edu.pk} \quad \texttt{iqrarabbasa@gmail.com}}
}
\fi
\date{}

\begin{document}
\maketitle

\begin{abstract}
Distilling domain-pretrained Vision Transformers into compact backbones offers a practical path to chest X-ray (CXR) deployment, yet what actually drives cross-hospital generalization remains unclear. We conduct a controlled empirical study of \texttt{RAD-DINO ViT-B/14} distillation on CheXpert-small across six evaluation panels: teacher-unseen VinDr-CXR and teacher-familiar NIH, MIMIC-CXR (validation, manual, automatic), and BRAX. Under matched foundations and 6-epoch budgets, we compare clean distillation (\texttt{Clean-KD}), patient-bank Fourier amplitude mixing with view-matched teacher targets (\texttt{PB-FKD}), and three-seed control experiments (\texttt{No-KD}, \texttt{Photometric Jitter}, \texttt{Fourier + Clean Teacher}, \texttt{Random-Donor FDA}), alongside three-seed \texttt{ResNet-50} KD and native $518^2$ teacher evaluation. Five findings emerge: (1) \texttt{Clean-KD} improves mean AUROC over \texttt{No-KD} on all five teacher-familiar panels ($+0.85$ to $+2.44\text{ pp}$) and raises VinDr AP ($+4.08\text{ pp}$), while lowering VinDr 3-seed $\text{LRAP}$ ($0.716 \rightarrow 0.645$) and $\text{Macro}_{\ge 30}$ AUROC ($0.881 \rightarrow 0.871$); (2) view-matched teacher targets improve mean AUROC over clean teacher targets on all six panels ($+0.29$ to $+0.62\text{ pp}$); (3) \texttt{PB-FKD} yields small, endpoint-specific shifts over \texttt{Clean-KD} on both backbones, and simpler \texttt{Photometric Jitter} exceeds \texttt{PB-FKD} on NIH and both manual and automatic MIMIC panels; (4) \texttt{ResNet-50} outperforms \texttt{MedMamba-S} on 5 of 6 panels ($+0.8$ to $+3.1\text{ pp}$ AUROC, smallest on unseen VinDr), and native $518^2$ teacher evaluation rules out $224^2$ downsampling as the cause of low teacher BRAX AUROC; and (5) \texttt{MedMamba-S} uses fewer parameters and GFLOPs than \texttt{ResNet-50} and \texttt{ConvNeXt-T}, but is $2.8$--$3.9\times$ slower on GPU and $23.2$--$24.0\times$ slower on single-thread CPU at batch size 1. Overall, when distilling CXR foundation models under short budgets, target-view consistency and backbone choice matter far more than complex Fourier mixing.
\end{abstract}

\section{Introduction}
Multi-label chest X-ray (CXR) classifiers trained on a single institutional source frequently exhibit degraded performance when deployed across external hospitals due to shifts in scanner hardware, acquisition protocols, patient demographics, and label extraction pipelines~\cite{irvin2019chexpert,wang2017chestxray8,johnson2019mimic}. Domain-pretrained Vision Transformers such as \texttt{RAD-DINO}~\cite{perez2025raddino} learn rich spatial representations from large-scale self-supervised pretraining on chest radiographs, whereas hybrid convolutional and selective state-space backbones such as \texttt{MedMamba}~\cite{yue2024medmamba,gu2024mamba} provide an alternative architectural inductive bias without quadratic self-attention scaling. Transferring knowledge from a frozen Transformer teacher to a Mamba student via knowledge distillation (KD)~\cite{hinton2015distilling} is therefore appealing, yet standard distillation on clean source images may leave the student sensitive to institutional contrast and style variations.

Rather than proposing a single new heuristic, we organize this controlled empirical study around four research questions: \textbf{(RQ1)} Does \texttt{RAD-DINO} distillation improve cross-cohort performance over hard-label training (\texttt{No-KD}), and does the effect differ between teacher-familiar and teacher-unseen cohorts? \textbf{(RQ2)} When augmenting student views with Fourier amplitude mixing, must teacher targets be computed on the matching augmented view rather than the clean image? \textbf{(RQ3)} Does patient-aware, projection-matched Fourier mixing (\texttt{PB-FKD}) outperform unconstrained \texttt{Random-Donor FDA} or simpler \texttt{Photometric Jitter}? \textbf{(RQ4)} How does a hybrid state-space student (\texttt{MedMamba-S}) compare to a standard CNN (\texttt{ResNet-50}) under the same distillation objective in both accuracy and real-world inference latency?

\begin{figure*}[t]
\centering
\resizebox{0.98\textwidth}{!}{%
\begin{tikzpicture}[
  node distance=0.85cm and 1.00cm,
  box/.style={draw=blue!45!black, rounded corners=3pt, align=center, font=\footnotesize, minimum height=0.95cm, inner sep=5pt, fill=blue!5},
  frozen/.style={draw=gray!60!black, rounded corners=3pt, align=center, font=\footnotesize, minimum height=0.95cm, inner sep=5pt, fill=gray!14},
  mem/.style={draw=orange!70!black, dashed, rounded corners=3pt, align=center, font=\footnotesize, minimum height=0.95cm, inner sep=5pt, fill=orange!8},
  loss/.style={draw=green!50!black, rounded corners=3pt, align=center, font=\footnotesize, minimum height=0.95cm, inner sep=5pt, fill=green!8},
  inf/.style={draw=teal!60!black, rounded corners=3pt, align=center, font=\footnotesize, minimum height=0.75cm, inner sep=5pt, fill=teal!8},
  arr/.style={-{Stealth[length=4.5pt]}, thick}
]
  \node[box] (src) {\textbf{1. Source Radiograph}\\$x_i$ (patient $p_i$, view $r_i$)};
  \node[mem, below=1.05cm of src] (bank) {\textbf{2. Donor Selection}\\Different patient ($p_j \neq p_i$)\\Same view ($r_j = r_i$)\\Batch first, else Bank ($\le 16$)};
  \node[box, right=1.15cm of bank] (fft) {\textbf{3. Fourier Mixing}\\Blend amplitudes $\tilde{A}_i$\\Keep recipient phase $\Phi_i$\\Mixed view $\tilde{x}_i$};
  \node[box, right=1.15cm of src] (views) {\textbf{4. Two Training Views}\\Clean view $x_i^0 = x_i$\\Mixed view $x_i^1 = \tilde{x}_i$};

  \node[frozen, right=1.15cm of views, yshift=1.10cm] (teacher) {\textbf{5a. Frozen Teacher}\\ \texttt{RAD-DINO} ($518^2$)\\View-matched logits \& patches};
  \node[box, right=1.15cm of views, yshift=-1.10cm] (student) {\textbf{5b. Trainable Student}\\ \texttt{MedMamba-S} ($224^2$)\\Stages 3--4 + classifier logits};

  \node[box, right=1.05cm of student] (proj) {\textbf{6. Cross-Arch Alignment}\\Cross-attn projectors ($\mathcal{A}$)\\+ frozen teacher tail ($\mathcal{H}^T$)};
  \node[loss, right=1.05cm of teacher] (obj) {\textbf{7. 4-Term Loss}\\Hard BCE + Pred KD\\+ Spatial + DCT Freq};
  \node[inf, below=0.65cm of proj, xshift=-0.4cm] (infer) {\textbf{Inference (Test Time):} Single clean image $\rightarrow$ \texttt{MedMamba-S} only\\(teacher, Fourier mixing, and projectors discarded)};

  \draw[arr] (src) -- (bank);
  \draw[arr] (bank) -- node[above, font=\scriptsize, yshift=1pt]{donor $x_j$} (fft);
  \draw[arr] (src) -- (views);
  \draw[arr] (fft.north) -- (views.south);
  \draw[arr] (views.east) -- (teacher.west);
  \draw[arr] (views.east) -- (student.west);
  \draw[arr] (student) -- (proj);
  \draw[arr] (teacher) -- (obj);
  \draw[arr] (proj.north) -- (obj.south);
  \draw[arr, dashed, teal!60!black] (student.south) |- (infer.west);
\end{tikzpicture}}
\caption{Overview of the training and inference pipeline (\textbf{PB-FKD} arm). Each source radiograph $x_i$ is paired with a projection-matched, different-patient donor $x_j$ from the minibatch or bounded memory ($\le 16$) to form a Fourier-mixed second view $\tilde{x}_i$. Both views pass through the frozen \texttt{RAD-DINO} teacher (providing view-matched targets) and the \texttt{MedMamba-S} student. At inference, only \texttt{MedMamba-S} is retained.}
\label{fig:arch}
\end{figure*}
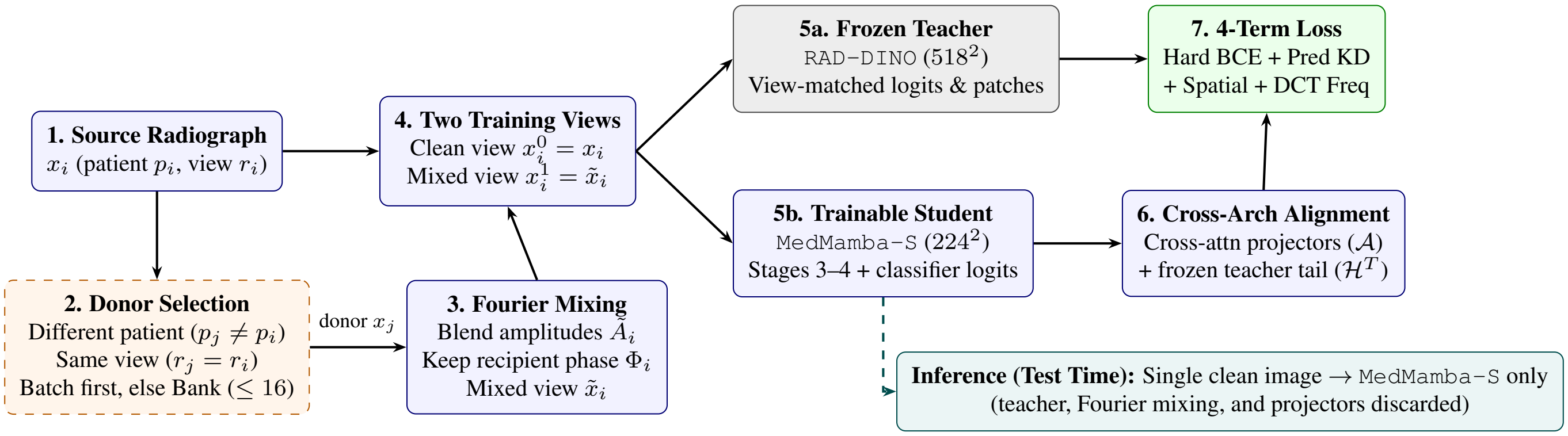

In this work, we conduct a controlled empirical study of \texttt{RAD-DINO $\rightarrow$ MedMamba-S} distillation built atop the \texttt{ScaleKD} spatial--frequency alignment interface~\cite{fan2024scalekd}. Alongside clean distillation (\texttt{Clean-KD}), we evaluate \textbf{PB-FKD} (Fig.~\ref{fig:arch}), which pairs each source radiograph with a different-patient, same-projection donor from the current minibatch or a bounded 16-entry in-epoch memory fallback, blends full-spectrum Fourier amplitudes while retaining recipient phase, and supervises both views with view-matched teacher targets. We further test three-seed control experiments---\texttt{No-KD}, \texttt{Photometric Jitter}, \texttt{Fourier + Clean Teacher}, and \texttt{Random-Donor FDA}---and benchmark GPU inference efficiency against \texttt{ResNet-50} and \texttt{ConvNeXt-T}.

Evaluating a \texttt{RAD-DINO}-distilled student across public CXR benchmarks requires accounting for teacher pretraining exposure. The public \texttt{RAD-DINO} checkpoint was trained self-supervised (without labels) on five public CXR datasets: MIMIC-CXR (368,960 images), CheXpert (223,648 images), NIH-CXR (112,120 images), PadChest (136,787 images), and BRAX (41,260 images)~\cite{perez2025raddino}. Among our six panels, only \textbf{VinDr-CXR}~\cite{nguyen2021vindr} is unseen by the teacher, whereas \textbf{NIH}, \textbf{MIMIC}, and \textbf{BRAX} represent \textbf{teacher-familiar} distributions (subject to representation exposure rather than label leakage).

\textbf{Contributions.}
\begin{enumerate}[leftmargin=1.2em, itemsep=0.25em]
  \item \textbf{Controlled evaluation of view-matched Fourier KD (\texttt{PB-FKD}) vs.\ clean KD:} Holding starting foundations, schedules, and optimizer budgets fixed across three continuation seeds, we show that \texttt{PB-FKD} produces small, endpoint-specific shifts over \texttt{Clean-KD} ($+0.14\text{ pp}$ NIH AUROC, $+0.28\text{ pp}$ BRAX AP, $-0.12\text{ pp}$ BRAX AUROC), while \texttt{PB-FKD + Scan} adds no consistent benefit.
  \item \textbf{Replicated causal controls (3 seeds):} Four matched controls (\texttt{No-KD}, \texttt{Photometric Jitter}, \texttt{Fourier + Clean Teacher}, \texttt{Random-Donor FDA}) demonstrate that distillation improves AUROC on all five familiar panels ($+0.85$ to $+2.44\text{ pp}$) while lowering VinDr $\text{LRAP}$ ($-7.1\text{ pp}$), view-matched teacher targets raise mean AUROC on all six panels ($+0.29$ to $+0.62\text{ pp}$), and simpler \texttt{Photometric Jitter} exceeds \texttt{PB-FKD} on NIH and both MIMIC test panels.
  \item \textbf{Multi-metric audit, 3-seed CNN comparison, and latency reality check:} Across teacher-unseen VinDr and five teacher-familiar panels, we report clinical triage ($\text{Macro}_{\ge 30}$, $\text{pAUROC}@0.1$, $\text{Sens}@95\%\text{Spec}$), $\text{LRAP}$, $\text{ECE}$, native $518^2$ teacher evaluation, 3-seed \texttt{ResNet-50} KD baselines, and hardware benchmarks showing that \texttt{MedMamba-S} reduces parameters and GFLOPs but is $2.8$--$3.9\times$ slower on GPU and $23.2$--$24.0\times$ slower on CPU at batch size 1 than \texttt{ResNet-50} and \texttt{ConvNeXt-T}.
\end{enumerate}

\section{Related Work}
\subsection{Cross-Architecture ViT-to-Mamba Distillation}
Knowledge distillation transfers soft predictions~\cite{hinton2015distilling,zhao2022dkd}, intermediate feature hints~\cite{romero2015fitnets,heo2019overhaul}, or relational and attention summaries~\cite{zagoruyko2017at,park2019rkd,tung2019spkd} from a teacher to a student. In image-classification KD, Beyer et al.~\cite{beyer2022consistent} showed that a ``patient and consistent'' teacher---using long training schedules and computing teacher targets on the exact same augmented view as the student---is critical for closing generalization gaps. While early KD theory focused on homogeneous CNN pairs, distilling from a patch-token Vision Transformer~\cite{dosovitskiy2021vit,touvron2021deit} into a visual state-space student (\texttt{MedMamba}~\cite{yue2024medmamba}, \texttt{Vim}~\cite{zhu2024vim}) introduces a structural mismatch between global self-attention and directional selective-scan recurrence~\cite{gu2024mamba}. Recent cross-architecture methods bridge this gap via attention-bridge modules~\cite{wang2026cab}, redundancy suppression~\cite{zhang2025crosskd}, universal adaptation~\cite{chen2025transmamba}, or spatial--frequency projectors. Specifically, \texttt{ScaleKD}~\cite{fan2024scalekd} projects student stage features into both spatial and frequency domains through a frozen teacher tail to match teacher patch and class tokens. We adopt this \texttt{ScaleKD} interface for \texttt{RAD-DINO $\rightarrow$ MedMamba-S} to test clean KD, patient-aware Fourier views with view-matched targets, and simpler augmentation baselines.

\subsection{Fourier Appearance Augmentation}
In domain generalization, swapping or interpolating Fourier amplitude spectra perturbs low-level style and contrast statistics while preserving phase-encoded spatial geometry~\cite{yang2020fda,xu2021fact,zhao2022tfsc}. Fourier-prompted KD has also been studied for long-tailed medical recognition~\cite{elbatel2024foprokd}, alongside spatial and feature mixing strategies such as Mixup~\cite{zhang2018mixup} and MixStyle~\cite{zhou2021mixstyle}. Unlike FDA~\cite{yang2020fda} (which mixes with external target-domain styles) or FACT~\cite{xu2021fact} (which employs co-teacher training), \texttt{PB-FKD} operates strictly within the labeled source collection, enforces same-projection different-patient donor selection, and uses a bounded in-epoch memory solely as a fallback when the minibatch lacks an eligible donor.

\subsection{Multi-Label CXR Evaluation Under Cohort Shift}
Evaluating CXR models across CheXpert~\cite{irvin2019chexpert}, NIH ChestX-ray8/14~\cite{wang2017chestxray8}, MIMIC-CXR~\cite{johnson2019mimic,johnson2024mimic}, VinDr-CXR~\cite{nguyen2021vindr}, and BRAX~\cite{reis2022brax} requires explicit label harmonization---unannotated findings must not be silently coerced to negatives---and dual reporting of ranking (macro AUROC) and prevalence-sensitive precision (macro AP), as the two metrics can diverge under class-prevalence shift. Moreover, Cohen et al.~\cite{cohen2020limits} argued that cross-domain CXR generalization failures stem primarily from label and annotation shift rather than image appearance alone. When using self-supervised medical foundation models like \texttt{RAD-DINO}~\cite{perez2025raddino}, evaluation must also distinguish between cohorts seen during teacher pretraining and unseen external cohorts.

\section{Method}
\subsection{Teacher, Student, and Representation Interface}
\textbf{Teacher (\texttt{RAD-DINO ViT-B/14}~\cite{perez2025raddino}):} The teacher is a 12-block Vision Transformer (768-dimensional tokens) fitted with a 14-output linear classification head (\texttt{Dropout(0.1)} + \texttt{Linear(768, 14)} on the CLS token). The head was trained for 30 epochs on the CheXpert-small source training split (achieving $0.7835$ 14-label macro AUROC and $0.7990$ shared-7 AUROC on the 9,200-image CheXpert common-audit split), and the same qualified checkpoint is shared across all experimental arms. For any $224\times 224$ RGB input view, the image passes through \texttt{RAD-DINO}'s native processor (resizing and cropping to $518\times 518$ with native normalization, without a second $1/255$ rescaling). Normalized final spatial tokens are reshaped to their native $37\times 37$ patch grid and adaptively average-pooled to $7\times 7$ ($P_{iv}^T \in \mathbb{R}^{768\times 7\times 7}$), while the pre-final-block class token ($c_{iv}^T$) and logits ($z_{iv}^T$) are retained. Both the teacher backbone and alignment tail stay frozen throughout distillation.

\textbf{Student (\texttt{MedMamba-S}~\cite{yue2024medmamba}):} The student is a hybrid convolutional and selective state-space backbone operating on $224\times 224$ ImageNet-normalized radiographs. All arms initialize from a shared \texttt{MedMamba-S} foundation trained for 24 epochs on CheXpert-small and selected at epoch 17 ($0.7739$ 14-label macro AUROC on the 10,000-image CheXpert development split; $0.7698$ 14-label / $0.7870$ shared-7 on the common-audit split). On a $224\times 224$ input, the backbone exposes four post-stage feature maps ($28\times 28\times 192$, $14\times 14\times 384$, $7\times 7\times 768$, and $7\times 7\times 768$). Stages 3 and 4 feed trainable spatial and frequency projectors during training. At inference, only the standard pooled final-stage classification head is retained, incurring zero extra parameters or latency.

\subsection{Patient-Aware Donor Selection and Memory Fallback}
Each source image $x_i \in [0,1]^{3\times 224\times 224}$ carries a real patient identifier $p_i$ and a projection tag $r_i \in \{\text{frontal}, \text{lateral}\}$. Within a minibatch $\mathcal{B}$ of size $B = 8$, eligible donors are defined by an identity rule ($p_j \neq p_i$) and an observation rule ($r_j = r_i$):
\begin{equation}
  \mathcal{D}_i^{\text{batch}} = \{ j \in \mathcal{B} : p_j \neq p_i,\ r_j = r_i \}.
\end{equation}
Neither rule inspects disease labels, and labels are never blended. If $\mathcal{D}_i^{\text{batch}} \neq \emptyset$, one donor is sampled uniformly at random. Otherwise, the same eligibility rules query a bounded patient-keyed memory $\mathcal{M}$ holding at most 16 recent clean source-image indices. To keep early and late items in the same batch symmetric, $\mathcal{M}$ is updated only after every item in $\mathcal{B}$ has selected its donor (overwriting a patient's previous entry if present, dropping oldest entries beyond 16, and resetting to empty at the start of each epoch). If neither $\mathcal{B}$ nor $\mathcal{M}$ yields a match, the second view copies the clean image. No external images, hospital tags, or target-domain radiographs ever enter $\mathcal{M}$.

\textbf{Precomputed Perturbation Schedule \& Memory Firing Statistics:} For exact reproducibility across arms and seeds, donor indices, application flags, and mixing strengths are precomputed per epoch $e$ using RNG seed $420000 + e$ on top of a fixed seed-42 source ordering. All three continuation seeds and both \texttt{PB-FKD} and \texttt{PB-FKD + Scan} share these identical schedules. Across all 6 epochs (300,000 source-image steps at $B=8$), minibatch lookup $\mathcal{D}_i^{\text{batch}}$ supplies an eligible donor for $73.92\%$ ($221{,}748$) of samples, the 16-entry memory fallback $\mathcal{M}$ fires for $\mathbf{25.79\%}$ ($77{,}358$) of samples (primarily when lateral or minority-projection scans lack a same-batch partner), and only $0.30\%$ ($894$) have no eligible donor. With nominal trigger probability $0.5$, Fourier mixing is actually applied on $49.86\%$ ($149{,}576$) of all steps.

\subsection{Full-Spectrum Fourier View Construction}
Let $\mathcal{F}$ denote the orthonormal 2D real Fourier transform applied channel-by-channel, with $\mathcal{F}(x_i) = A_i \exp(i \Phi_i)$. When an eligible donor $d(i)$ exists, Fourier mixing triggers with nominal probability $0.5$ using strength $\alpha_i \sim \mathcal{U}(0, 0.5)$. \texttt{PB-FKD} linearly interpolates the full-spectrum amplitudes while retaining the recipient's phase $\Phi_i$, reconstructs via inverse FFT, and clips to $[0,1]$ prior to ImageNet channel normalization:
\begin{equation}
  \tilde{A}_i = (1 - \alpha_i) A_i + \alpha_i A_{d(i)}, \qquad
  \tilde{x}_i = \operatorname{clip}_{[0,1]} \!\left[ \mathcal{F}^{-1} \!\left( \tilde{A}_i \exp(i \Phi_i) \right) \right].
\end{equation}
When mixing is skipped or no donor is available, $\tilde{x}_i = x_i$ without running an FFT. Each training step concatenates the 8 clean views $x_i^0 = x_i$ and 8 second views $x_i^1 = \tilde{x}_i$ ($2B = 16$). Both views inherit the recipient's hard labels $y_{ic}$ and finite-target mask $m_{ic}$, and each view $v \in \{0,1\}$ receives \textbf{view-matched} teacher targets $(z_{iv}^T, P_{iv}^T, c_{iv}^T)$ computed on the exact same pixels.

\subsection{Spatial--Frequency Alignment and Complete Objective}
Following \texttt{ScaleKD}~\cite{fan2024scalekd}, for each branch $b \in \{s, f\}$, trainable 8-head cross-attention projectors $\mathcal{A}_{3,b}, \mathcal{A}_{4,b}$ map student stage features $F_3^S, F_4^S$ to 49 teacher-width tokens, which pass through the frozen final teacher block $\mathcal{H}^T$ (with gradients flowing back into the projectors and student) using the detached view-specific class token $c^T$:
\begin{equation}
  U_{3,b} = \mathcal{H}^T \big(\mathcal{A}_{3,b}(F_3^S; Q_b),\, c^T\big), \quad
  U_{4,b} = \mathcal{H}^T \big(\mathcal{A}_{4,b}(F_4^S; U_{3,b}),\, c^T\big),
\end{equation}
where $Q_b$ are learned Stage-3 queries. Let $\mathcal{N}$ normalize spatial channel vectors, $\mathcal{R}$ reshape tokens to $7\times 7$, and $\mathcal{J}(X) = \mathcal{C}^{-1}(M \odot \mathcal{C}(X))$ apply 2D DCT DC-suppression ($M_{00}=0$, $M_{uv}=1$ otherwise):
\begin{align}
  \mathcal{L}_{\text{sp}} &= \frac{0.08}{2B} \sum_{i,v} \sum_{\ell \in \{3,4\}} \big\| \mathcal{N}(\mathcal{R} U_{iv\ell,s}) - \mathcal{N}(P_{iv}^T) \big\|_F^2, \\
  \mathcal{L}_{\text{fr}} &= \frac{0.06}{2B} \sum_{i,v} \sum_{\ell \in \{3,4\}} \big\| \mathcal{N}(\mathcal{J}(\mathcal{R} U_{iv\ell,f})) - \mathcal{N}(\mathcal{J}(P_{iv}^T)) \big\|_F^2.
\end{align}
The hard-label loss $\mathcal{L}_H$ averages masked multi-label binary cross-entropy over valid image--finding pairs across both views:
\begin{equation}
  \mathcal{L}_H = \frac{1}{2} \sum_{v=0}^{1} \frac{\sum_{i,c} m_{ic}\,\ell_{\text{BCE}}(z_{icv}^S, y_{ic})}{\max(1, \sum_{i,c} m_{ic})},
\end{equation}
and the prediction KD loss $\mathcal{L}_P$ applies temperature-scaled ($\tau = 4$) soft-target Bernoulli BCE across all $C=14$ teacher outputs~\cite{hinton2015distilling}:
\begin{equation}
  \mathcal{L}_P = \frac{\tau^2}{2BC} \sum_{i,v,c} \big[ -q_{icv}\log p_{icv} - (1-q_{icv})\log(1-p_{icv}) \big],
\end{equation}
where $q_{icv} = \sigma(z_{icv}^T/\tau)$ and $p_{icv} = \sigma(z_{icv}^S/\tau)$. The complete FP32 training objective is:
\begin{equation}
  \mathcal{L} = \mathcal{L}_H + \mathcal{L}_P + \mathcal{L}_{\text{sp}} + \mathcal{L}_{\text{fr}}.
\end{equation}

\subsection{Matched Controls and Scan-Conditioning Ablation}
All three arms share identical starting checkpoints, 6-epoch continuation budgets, and AdamW optimization ($\text{lr} = 10^{-5}$, weight decay $0.05$, no scheduler, AMP student backbone, FP32 alignment/loss):
\begin{enumerate}[leftmargin=1.2em, itemsep=0.2em]
  \item \textbf{\texttt{Clean} (Control):} Receives a second clean copy ($x_i^1 = x_i$) with corresponding clean teacher targets.
  \item \textbf{\texttt{PB-FKD} (Fourier + View-Matched KD):} Receives the scheduled patient-bank Fourier views and view-matched teacher targets. \texttt{PB-FKD} $-$ \texttt{Clean} estimates the combined second-view-and-teacher-target intervention.
  \item \textbf{\texttt{PB-FKD + Scan} (Ablation):} Uses the exact same Fourier views and teacher targets as \texttt{PB-FKD}, adding a zero-initialized scan-energy query conditioner. Because it yields negligible shifts ($-0.02$ to $+0.05\text{ pp}$ AUROC; $-0.06$ to $+0.06\text{ pp}$ AP), we report its results in Table~\ref{tab:main} and omit further discussion.
\end{enumerate}

\section{Experimental Setup}
\textbf{Source Training \& Selection:} CheXpert-small~\cite{irvin2019chexpert} is partitioned into patient-disjoint splits of \textbf{50,000 training} and \textbf{10,000 development} images (distinct from CheXpert's 234-image official validation set). Following the standard CheXpert training convention, the source loader encodes blank entries as negative ($0.0$) and masks uncertain entries ($-1$) via $m_{ic}$, whereas external evaluation intentionally never coerces unannotated findings to negatives so label-policy differences are not mistaken for model errors. Checkpoints are selected on the development split by highest 14-label macro AUROC (earliest epoch on a tie) across \textbf{three continuation seeds (42, 43, 44)} over 6 epochs.

\textbf{Evaluation Panels (Teacher-Unseen vs.\ Teacher-Familiar):}
We evaluate all nine fitted checkpoints across six panels using declared label mappings over seven shared findings (atelectasis, cardiomegaly, consolidation, edema, pneumonia, pneumothorax, and pleural effusion), preserving each dataset's native evaluation unit without coercing unannotated findings to negatives:
\begin{itemize}[leftmargin=1.2em, itemsep=0.2em]
  \item \textbf{VinDr-CXR official test (Teacher-Unseen)~\cite{nguyen2021vindr}:} 3,000 images, 6 eligible findings (edema omitted due to zero test positives); image-level paired bootstrap. This is the only panel absent from \texttt{RAD-DINO}'s pretraining corpus.
  \item \textbf{NIH official test (Teacher-Familiar)~\cite{wang2017chestxray8}:} 25,596 images, 7 findings; patient-clustered bootstrap. All evaluated NIH test IDs match the local \texttt{RAD-DINO} pretraining ID list (self-supervised representation exposure without labels).
  \item \textbf{MIMIC-CXR validation / manual test / automatic test (Teacher-Familiar)~\cite{johnson2019mimic,johnson2024mimic}:} 1,733 / 596 / 3,041 studies, 7 findings; patient-clustered bootstrap. Manual and automatic test labels follow the MIMIC-CXR-JPG CheXpert-labeler and curated evaluation splits~\cite{johnson2019mimic,irvin2019chexpert}. MIMIC validation is used strictly as a held-out evaluation panel and was never used for model or checkpoint selection.
  \item \textbf{BRAX frontal subset (Teacher-Familiar)~\cite{reis2022brax}:} 18,424 studies, 7 findings; patient-clustered bootstrap. Although external to student training, BRAX (41,260 images) is listed in \texttt{RAD-DINO}'s self-supervised pretraining corpus~\cite{perez2025raddino}.
\end{itemize}

Four controls used the same epoch-17 \texttt{MedMamba-S} foundation checkpoint, frozen \texttt{RAD-DINO} teacher for KD, 50,000 CheXpert training images and 10,000 patient-disjoint development images. The donor and augmentation schedules used seed 42. The four seed-42 fits were extended with eight six-epoch fits at continuation seeds 43 and 44. Checkpoint selection used source-development 14-label macro AUROC before external scoring. Across \emph{all three} seeds (42, 43, and 44), \texttt{No-KD} selected epoch 1 while all KD controls (\texttt{Clean-KD}, \texttt{PB-FKD}, \texttt{Fourier + CleanT}, \texttt{Random-Donor FDA}, and \texttt{Photometric Jitter}) selected epoch 6. Thus, the KD arms were still improving at the 6-epoch cutoff (consistent with Beyer et al.~\cite{beyer2022consistent}), and \texttt{No-KD} effectively reflects the foundation plus one epoch, so \texttt{Clean-KD} vs.\ \texttt{No-KD} partly compares 6 epochs of continuation against 1. For the \texttt{ResNet-50} CNN baseline (ImageNet-1K-V2 initialization, AdamW $\mathrm{lr}=10^{-4}$, weight decay $0.05$, $1\times 1$ projections mapping \texttt{layer3} $1024\to 768$ pooled to $7\times 7$ and \texttt{layer4} $2048\to 768$ into the same \texttt{ScaleKD} adapter, 6 epochs), seeds 42, 43, and 44 selected epochs 4, 3, and 3, respectively. Each selected model was evaluated on six external panels.

\textbf{Metrics \& Statistical Scope:} We report our locked evaluation suite: threshold-free macro AUROC and macro AP (mean $\pm$ sample SD across 3 continuation seeds, rounded to 3 decimal places; paired deltas in percentage points, $\text{pp}$, to 2 decimal places), prevalence-filtered macro scores ($\ge 30$ positives and $\ge 30$ negatives), high-specificity clinical triage metrics (partial AUROC at $\text{FPR}\le 0.1$, $\text{pAUROC}@0.1$, and Sensitivity at 95\% Specificity), within-image multi-label Label Ranking Average Precision ($\text{LRAP}$; computed after excluding images with any unannotated shared label or zero positive findings, avoiding the scikit-learn default of scoring all-negative rows as $1.0$), prevalence-weighted micro AUROC/AP, and 10-bin Expected Calibration Error ($\text{ECE}$). Within-seed nominal 95\% paired bootstrap intervals quantify test-set sampling uncertainty conditional on each fitted checkpoint without multiplicity correction; they do not capture between-seed training variance.

\section{Results}
\subsection{Matched Three-Seed Comparison Across Six Panels}
\begin{figure}[t]
\centering
\begin{tikzpicture}
\begin{axis}[
  xbar,
  width=0.96\columnwidth,
  height=4.9cm,
  bar width=5.5pt,
  xlabel={$\Delta$ Percentage Points (\texttt{PB-FKD} $-$ \texttt{Clean})},
  xlabel style={font=\scriptsize},
  symbolic y coords={BRAX,MIMIC auto,MIMIC manual,MIMIC val,NIH,VinDr},
  ytick=data,
  yticklabel style={font=\scriptsize},
  xticklabel style={font=\scriptsize},
  xmin=-0.45, xmax=0.55,
  xmajorgrids=true,
  grid style={dashed,gray!35},
  legend style={at={(0.5,1.07)},anchor=south,font=\tiny,legend columns=2}
]
\addplot+[fill=blue!55!white, draw=blue!70!black, error bars/.cd, x dir=both, x explicit] coordinates {
  (0.10,VinDr) +- (0.27,0.27)
  (0.14,NIH) +- (0.02,0.02)
  (0.06,MIMIC val) +- (0.10,0.10)
  (-0.07,MIMIC manual) +- (0.19,0.19)
  (-0.06,MIMIC auto) +- (0.06,0.06)
  (-0.12,BRAX) +- (0.30,0.30)
};
\addplot+[fill=orange!65!white, draw=orange!80!black, error bars/.cd, x dir=both, x explicit] coordinates {
  (0.30,VinDr) +- (0.19,0.19)
  (0.08,NIH) +- (0.11,0.11)
  (-0.03,MIMIC val) +- (0.08,0.08)
  (0.06,MIMIC manual) +- (0.25,0.25)
  (-0.06,MIMIC auto) +- (0.04,0.04)
  (0.28,BRAX) +- (0.16,0.16)
};
\draw[black, thin] (axis cs:0,BRAX) -- (axis cs:0,VinDr);
\legend{$\Delta$ AUROC, $\Delta$ AP}
\end{axis}
\end{tikzpicture}
\caption{Mean paired \texttt{PB-FKD} $-$ \texttt{Clean} differences (percentage points, $\pm$ SD across 3 continuation seeds) on all six panels.}
\label{fig:deltas}
\end{figure}
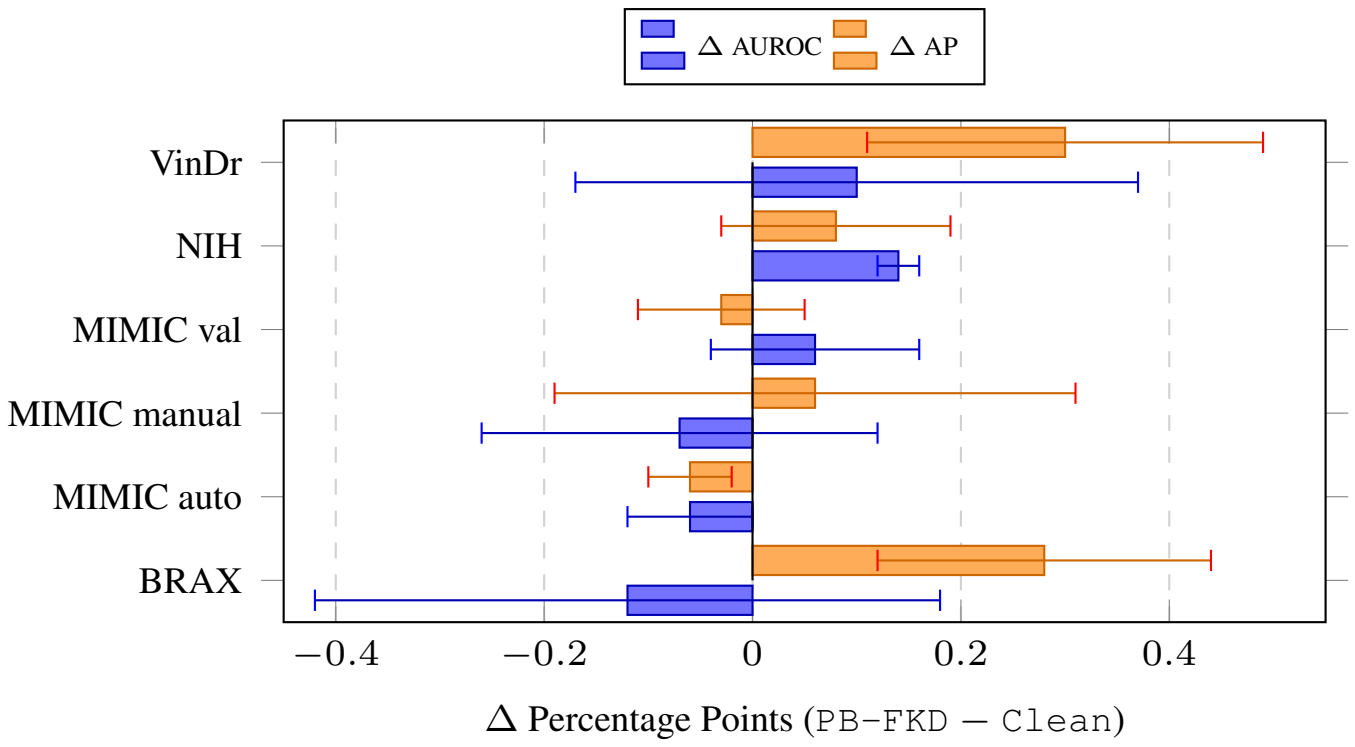

Table~\ref{tab:main} reports three-seed macro AUROC and macro AP across all six panels for both \texttt{MedMamba-S} and \texttt{ResNet-50}, and Fig.~\ref{fig:deltas} visualizes the paired \texttt{MedMamba-S} \texttt{PB-FKD} $-$ \texttt{Clean} differences in percentage points. On \texttt{MedMamba-S}, \texttt{PB-FKD} increases mean macro AUROC on \textbf{3 of 6} panels (VinDr, NIH, MIMIC validation) and mean macro AP on \textbf{4 of 6} panels (VinDr, NIH, MIMIC manual, BRAX). On the truly teacher-unseen \textbf{VinDr} panel, \texttt{MedMamba-S} \texttt{PB-FKD} improves mean AUROC by $+0.10\text{ pp}$ ($0.875 \rightarrow 0.876$) and mean AP by $+0.30\text{ pp}$ ($0.403 \rightarrow 0.406$), though with substantial seed-to-seed spread ($\pm 0.27\text{ pp}$ AUROC, $\pm 0.19\text{ pp}$ AP). Across three seeds on \texttt{ResNet-50}, \texttt{ResNet-50} outperforms \texttt{MedMamba-S} on 5 of 6 panels ($+0.8$ to $+3.1\text{ pp}$ AUROC and $+3.2$ to $+6.0\text{ pp}$ AP on VinDr, NIH, and MIMIC---smallest on teacher-unseen VinDr at $+0.8\text{ pp}$), trailing only on BRAX AUROC ($0.701$--$0.704$ vs.\ $0.731$--$0.732$), while \texttt{ResNet-50} \texttt{PB-FKD} vs.\ \texttt{Clean} remains within $0.1$--$0.5\text{ pp}$ across all panels. Note that \texttt{ResNet-50} exhibits higher seed variance (e.g., BRAX \texttt{Clean} $\pm 0.024$; VinDr \texttt{PB-FKD} AP $\pm 0.022$), so \texttt{ResNet-50} differences below $2\text{ pp}$ should be treated as unresolved.

Across the teacher-familiar panels, only two endpoints show positive within-seed paired bootstrap intervals in all three continuation seeds (Table~\ref{tab:intervals}): \textbf{NIH macro AUROC} ($+0.14\text{ pp}$, $0.752 \rightarrow 0.753$) and \textbf{BRAX macro AP} ($+0.28\text{ pp}$, $0.095 \rightarrow 0.098$). Conversely, both automatic-MIMIC endpoints decrease ($-0.06\text{ pp}$), and BRAX macro AUROC decreases ($-0.12\text{ pp}$). Because seed-level SDs ($0.02$--$0.30\text{ pp}$) are comparable in magnitude to the mean shifts and only 2 of 12 panel--metric endpoints are all-seed positive without multiplicity adjustment, these results represent conditional empirical trends rather than definitive proof of universal superiority.

\begin{table*}[t]
\centering
\caption{Matched three-seed comparison across teacher-unseen (VinDr) and teacher-familiar CXR panels (mean $\pm$ sample SD across 3 seeds, 42--44, for both \texttt{MedMamba-S} and \texttt{ResNet-50}).}
\label{tab:main}
\resizebox{\textwidth}{!}{%
\small
\begin{tabular}{llcc|llcc}
\toprule
\textbf{Panel (Exposure)} & \textbf{Method} & \textbf{Macro AUROC} & \textbf{Macro AP} & \textbf{Panel (Exposure)} & \textbf{Method} & \textbf{Macro AUROC} & \textbf{Macro AP} \\
\midrule
VinDr & \texttt{MedMamba} Clean & $0.875 \pm 0.003$ & $0.403 \pm 0.008$ & MIMIC manual & \texttt{MedMamba} Clean & $0.766 \pm 0.002$ & $0.423 \pm 0.003$ \\
(Unseen) & \texttt{MedMamba} PB-FKD & $0.876 \pm 0.005$ & $0.406 \pm 0.006$ & (Familiar) & \texttt{MedMamba} PB-FKD & $0.765 \pm 0.002$ & $0.424 \pm 0.002$ \\
         & \texttt{MedMamba} + Scan & $0.876 \pm 0.004$ & $0.406 \pm 0.004$ &            & \texttt{MedMamba} + Scan & $0.766 \pm 0.002$ & $0.423 \pm 0.002$ \\
         & \texttt{ResNet-50} Clean & $0.883 \pm 0.005$ & $\mathbf{0.462 \pm 0.013}$ &            & \texttt{ResNet-50} Clean & $0.794 \pm 0.007$ & $0.483 \pm 0.001$ \\
         & \texttt{ResNet-50} PB-FKD & $\mathbf{0.884 \pm 0.005}$ & $0.457 \pm 0.022$ &            & \texttt{ResNet-50} PB-FKD & $\mathbf{0.796 \pm 0.001}$ & $\mathbf{0.484 \pm 0.005}$ \\
\midrule
NIH & \texttt{MedMamba} Clean & $0.752 \pm 0.001$ & $0.223 \pm 0.001$ & MIMIC auto & \texttt{MedMamba} Clean & $0.743 \pm 0.001$ & $0.374 \pm 0.001$ \\
(Familiar) & \texttt{MedMamba} PB-FKD & $0.753 \pm 0.001$ & $0.223 \pm 0.001$ & (Familiar) & \texttt{MedMamba} PB-FKD & $0.742 \pm 0.001$ & $0.373 \pm 0.001$ \\
           & \texttt{MedMamba} + Scan & $0.753 \pm 0.001$ & $0.224 \pm 0.001$ &            & \texttt{MedMamba} + Scan & $0.743 \pm 0.001$ & $0.373 \pm 0.002$ \\
           & \texttt{ResNet-50} Clean & $\mathbf{0.780 \pm 0.001}$ & $0.254 \pm 0.003$ &            & \texttt{ResNet-50} Clean & $\mathbf{0.769 \pm 0.007}$ & $\mathbf{0.409 \pm 0.004}$ \\
           & \texttt{ResNet-50} PB-FKD & $0.779 \pm 0.004$ & $\mathbf{0.255 \pm 0.003}$ &            & \texttt{ResNet-50} PB-FKD & $0.768 \pm 0.001$ & $0.408 \pm 0.001$ \\
\midrule
MIMIC val & \texttt{MedMamba} Clean & $0.781 \pm 0.003$ & $0.352 \pm 0.003$ & BRAX & \texttt{MedMamba} Clean & $\mathbf{0.732 \pm 0.005}$ & $0.095 \pm 0.002$ \\
(Familiar) & \texttt{MedMamba} PB-FKD & $0.781 \pm 0.002$ & $0.351 \pm 0.003$ & (Familiar) & \texttt{MedMamba} PB-FKD & $0.731 \pm 0.005$ & $0.098 \pm 0.002$ \\
           & \texttt{MedMamba} + Scan & $0.781 \pm 0.002$ & $0.351 \pm 0.003$ &            & \texttt{MedMamba} + Scan & $0.732 \pm 0.004$ & $0.098 \pm 0.002$ \\
           & \texttt{ResNet-50} Clean & $\mathbf{0.797 \pm 0.004}$ & $\mathbf{0.394 \pm 0.004}$ &            & \texttt{ResNet-50} Clean & $0.701 \pm 0.024$ & $0.111 \pm 0.007$ \\
           & \texttt{ResNet-50} PB-FKD & $0.796 \pm 0.002$ & $0.393 \pm 0.004$ &            & \texttt{ResNet-50} PB-FKD & $0.704 \pm 0.008$ & $\mathbf{0.112 \pm 0.006}$ \\
\bottomrule
\end{tabular}}
\end{table*}

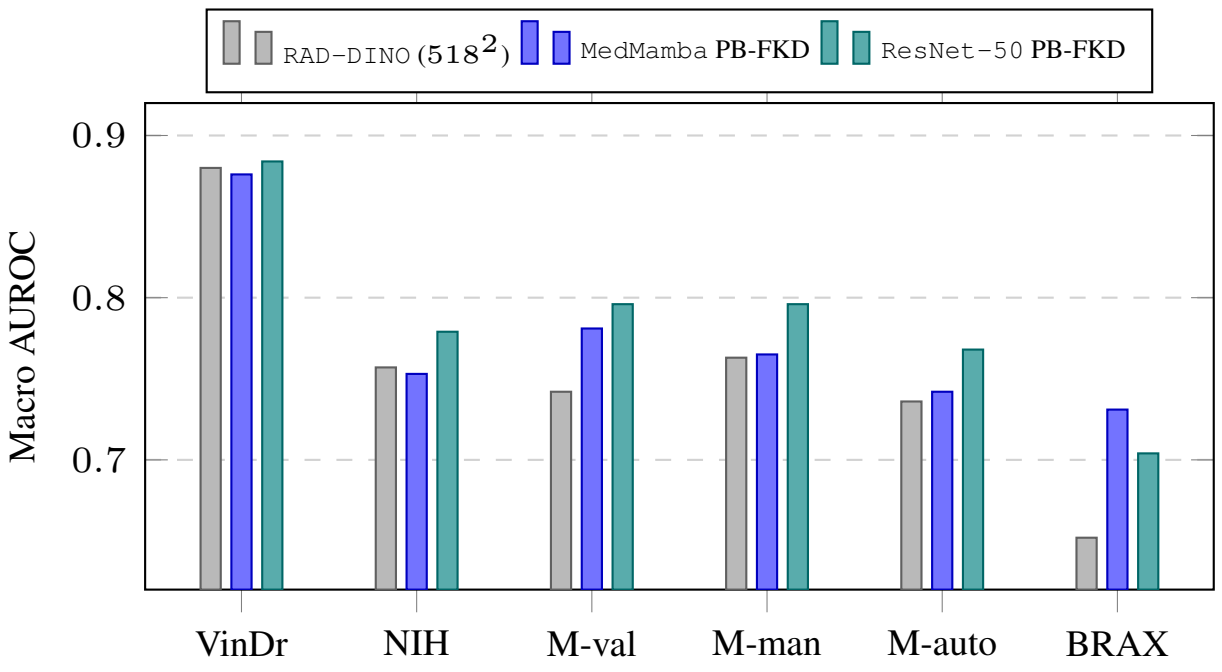
\begin{figure}[t]
\centering
\begin{tikzpicture}
\begin{axis}[
  ybar,
  width=0.98\columnwidth,
  height=4.8cm,
  bar width=3.8pt,
  ylabel={Macro AUROC},
  ylabel style={font=\scriptsize},
  symbolic x coords={VinDr,NIH,MIMICv,MIMICm,MIMICa,BRAX},
  xticklabels={VinDr,NIH,M-val,M-man,M-auto,BRAX},
  xtick=data,
  xticklabel style={font=\scriptsize},
  yticklabel style={font=\scriptsize},
  ymin=0.62, ymax=0.92,
  ymajorgrids=true,
  grid style={dashed,gray!35},
  legend style={at={(0.5,1.02)},anchor=south,font=\tiny,legend columns=3},
  enlarge x limits=0.11
]
\addplot+[fill=gray!55!white, draw=gray!75!black] coordinates {
  (VinDr,0.880) (NIH,0.757) (MIMICv,0.742) (MIMICm,0.763) (MIMICa,0.736) (BRAX,0.652)
};
\addplot+[fill=blue!55!white, draw=blue!75!black] coordinates {
  (VinDr,0.876) (NIH,0.753) (MIMICv,0.781) (MIMICm,0.765) (MIMICa,0.742) (BRAX,0.731)
};
\addplot+[fill=teal!65!white, draw=teal!80!black] coordinates {
  (VinDr,0.884) (NIH,0.779) (MIMICv,0.796) (MIMICm,0.796) (MIMICa,0.768) (BRAX,0.704)
};
\legend{\texttt{RAD-DINO} ($518^2$), \texttt{MedMamba} PB-FKD, \texttt{ResNet-50} PB-FKD}
\end{axis}
\end{tikzpicture}
\caption{Three-seed \texttt{PB-FKD} Macro AUROC across student backbones (\texttt{MedMamba-S} vs.\ \texttt{ResNet-50}) relative to the native $518^2$ \texttt{RAD-DINO} teacher.}
\label{fig:backbone}
\end{figure}

\begin{table}[t]
\centering
\caption{Mean paired \texttt{PB-FKD} $-$ \texttt{Clean} differences (pp) and seed-wise nominal 95\% paired intervals for all-seed positive endpoints.}
\label{tab:intervals}
\resizebox{\columnwidth}{!}{%
\begin{tabular}{lcc}
\toprule
\textbf{Panel / Endpoint} & $\Delta$ \textbf{AUROC (pp)} & $\Delta$ \textbf{AP (pp)} \\
\midrule
VinDr (Unseen) & $+0.10 \pm 0.27$ & $+0.30 \pm 0.19$ \\
NIH (Familiar) & $+0.14 \pm 0.02$ & $+0.08 \pm 0.11$ \\
MIMIC val (Familiar) & $+0.06 \pm 0.10$ & $-0.03 \pm 0.08$ \\
MIMIC manual (Familiar) & $-0.07 \pm 0.19$ & $+0.06 \pm 0.25$ \\
MIMIC auto (Familiar) & $-0.06 \pm 0.06$ & $-0.06 \pm 0.04$ \\
BRAX (Familiar) & $-0.12 \pm 0.30$ & $+0.28 \pm 0.16$ \\
\midrule
\textbf{All-Seed Positive} & \textbf{Seed 42 / 43 / 44} & \textbf{Nominal 95\% Intervals} \\
\midrule
NIH AUROC (pp) & $+0.16 / +0.12 / +0.14$ & $[0.07,0.26] / [0.03,0.20] / [0.04,0.24]$ \\
BRAX AP (pp) & $+0.46 / +0.25 / +0.14$ & $[0.37,0.56] / [0.17,0.36] / [0.04,0.27]$ \\
\bottomrule
\end{tabular}}
\end{table}

\subsection{Per-Finding Analysis: Rare-Class Artifacts on BRAX}
Macro averages can obscure sharp pathology-level behavior and amplify rare-class variance. Table~\ref{tab:brax} breaks down \texttt{PB-FKD} $-$ \texttt{Clean} across all seven eligible findings on BRAX (18,424 studies). \textbf{Cardiomegaly} (1,437 positives) improves on both metrics in all three seeds (up to $+1.76\text{ pp}$ AUROC and $+2.87\text{ pp}$ AP), and \textbf{Pleural Effusion} (501 positives) improves on AP in all seeds ($+0.26$ to $+0.58\text{ pp}$). Conversely, \textbf{Edema} contains only \textbf{9 positive studies} out of 18,424 and drops sharply in AUROC ($-0.64$, $-4.12$, $-3.20\text{ pp}$), single-handedly pulling the 7-finding macro AUROC negative despite the macro AP gain. Similarly, on NIH (25,596 images), \textbf{Cardiomegaly}, \textbf{Pneumonia} ($+0.52$ to $+0.71\text{ pp}$ AUROC), and \textbf{Pneumothorax} ($+0.48$ to $+0.63\text{ pp}$ AUROC) improve in every seed on both metrics, while Edema declines. Including ultra-rare classes ($<30$ positives) unweighted in macro AUROC introduces substantial rank noise, motivating minimum-positivity thresholds or prevalence-weighted micro reporting in future benchmarks.

\begin{table}[t]
\centering
\caption{BRAX per-finding \texttt{PB-FKD} $-$ \texttt{Clean} ($\Delta$AUROC / $\Delta$AP in percentage points) across all three continuation seeds.}
\label{tab:brax}
\resizebox{\columnwidth}{!}{%
\scriptsize
\begin{tabular}{lcccc}
\toprule
\textbf{Finding} & \textbf{Pos/Total} & \textbf{Seed 42} & \textbf{Seed 43} & \textbf{Seed 44} \\
\midrule
Atelectasis & 1217/18424 & $+0.21/+0.24$ & $-0.26/-0.17$ & $+0.16/+0.02$ \\
Cardiomegaly & 1437/18424 & $+1.76/+2.87$ & $+0.57/+0.90$ & $+0.41/+0.27$ \\
Consolidation & 1033/18424 & $-0.40/-0.11$ & $+0.81/+0.11$ & $-0.36/-0.13$ \\
Edema & 9/18424 & $-0.64/-0.00$ & $-4.12/-0.01$ & $-3.20/-0.01$ \\
Pneumonia & 240/18424 & $-0.12/-0.08$ & $+0.69/+0.27$ & $+0.27/+0.11$ \\
Pneumothorax & 32/18424 & $+0.53/+0.00$ & $-0.00/+0.10$ & $+0.65/+0.03$ \\
Pleural Eff. & 501/18424 & $+0.20/+0.29$ & $+0.04/+0.58$ & $-0.07/+0.26$ \\
\bottomrule
\end{tabular}}
\end{table}

\subsection{Scan-Conditioning Ablation}
Adding the zero-initialized scan-energy query conditioner on top of identical Fourier views and teacher targets yields negligible, bidirectional shifts relative to \texttt{PB-FKD}: mean $\Delta$ AUROC ranges from $-0.02\text{ pp}$ (NIH) to $+0.05\text{ pp}$ (BRAX), and mean $\Delta$ AP ranges from $-0.06\text{ pp}$ (MIMIC manual) to $+0.06\text{ pp}$ (VinDr). Extra training-time query expressivity therefore does not improve external transfer under this protocol.

\subsection{High-Specificity Triage, LRAP, and Calibration}
To evaluate clinical triage operating points, within-image multi-label ranking, and calibration (Table~\ref{tab:micro_cal}), we compute $\text{Macro}_{\ge 30}$ AUROC/AP (excluding classes with $<30$ positives), $\text{pAUROC}@0.1$, Sensitivity at 95\% Specificity, $\text{LRAP}$, micro AUROC/AP, and 10-bin ECE across all three seeds. Removing 9-positive Edema on BRAX flips \texttt{PB-FKD} $-$ \texttt{Clean} macro AUROC from $-0.12\text{ pp}$ to $\mathbf{+0.30\text{ pp}}$ ($0.744 \rightarrow 0.747$) and raises macro AP to $\mathbf{+0.33\text{ pp}}$ ($0.111 \rightarrow 0.115$). Furthermore, \texttt{PB-FKD} matches or improves $\text{pAUROC}@0.1$ on all 6 panels (tying at 3 decimals on VinDr, MIMIC validation, and MIMIC manual, and improving on NIH, MIMIC automatic, and BRAX) and improves $\text{LRAP}$ on 4 of 6 panels (including $+0.35\text{ pp}$ on teacher-unseen VinDr, $0.645 \rightarrow 0.648$). Conversely, Sensitivity at 95\% Specificity is lower on 4 of 6 panels (VinDr $0.562 \rightarrow 0.556$, NIH $0.218 \rightarrow 0.217$, MIMIC validation $0.254 \rightarrow 0.253$, MIMIC manual $0.275 \rightarrow 0.271$) and higher on MIMIC automatic ($+0.2\text{ pp}$) and BRAX ($+0.75\text{ pp}$); micro AUROC decreases slightly ($-0.01$ to $-0.52\text{ pp}$) and ECE increases slightly on five of six panels ($+0.0002$ to $+0.0029$; improving only on MIMIC manual, $0.036 \rightarrow 0.034$).

\begin{table*}[t]
\centering
\caption{Locked clinical triage, multi-label ranking ($\text{LRAP}$), micro, and calibration metrics (\texttt{Clean} / \texttt{PB-FKD}, 3-seed mean for both \texttt{MedMamba-S} and \texttt{ResNet-50}).}
\label{tab:micro_cal}
\scriptsize
\begin{tabular}{lccccccc}
\toprule
\textbf{Panel (Backbone)} & \textbf{Macro$_{\ge 30}$ AUC} & \textbf{pAUROC$@0.1$} & \textbf{Sens$@95\%$Sp} & \textbf{LRAP} & \textbf{Micro AUC} & \textbf{Micro AP} & \textbf{ECE} \\
\midrule
VinDr (\texttt{MedMamba-S}) & $0.871 / \mathbf{0.872}$ & $0.749 / 0.749$ & $0.562 / 0.556$ & $0.645 / \mathbf{0.648}$ & $0.809 / 0.806$ & $0.323 / 0.320$ & $0.016 / 0.017$ \\
NIH (\texttt{MedMamba-S}) & $0.752 / \mathbf{0.753}$ & $0.582 / 0.582$ & $0.218 / 0.217$ & $0.641 / 0.638$ & $0.775 / 0.775$ & $0.275 / 0.273$ & $0.050 / 0.052$  \\
MIMIC val (\texttt{MedMamba-S}) & $0.781 / 0.781$ & $0.600 / 0.600$ & $0.254 / 0.253$ & $0.698 / \mathbf{0.700}$ & $0.814 / 0.813$ & $0.482 / 0.480$ & $0.025 / 0.025$ \\
MIMIC man (\texttt{MedMamba-S}) & $0.776 / 0.776$ & $0.609 / 0.609$ & $0.275 / 0.271$ & $0.741 / \mathbf{0.743}$ & $0.825 / 0.823$ & $0.595 / 0.595$ & $0.036 / \mathbf{0.034}$  \\
MIMIC auto (\texttt{MedMamba-S}) & $0.743 / 0.742$ & $0.579 / \mathbf{0.580}$ & $0.209 / \mathbf{0.211}$ & $0.711 / \mathbf{0.713}$ & $0.798 / 0.797$ & $0.521 / 0.520$ & $0.038 / 0.039$ \\
BRAX (\texttt{MedMamba-S}) & $0.744 / \mathbf{0.747}$ & $0.576 / \mathbf{0.579}$ & $0.208 / \mathbf{0.216}$ & $0.544 / 0.541$ & $0.730 / 0.728$ & $0.098 / \mathbf{0.100}$ & $0.028 / 0.030$ \\
\midrule
VinDr (\texttt{ResNet-50}) & $0.874 / 0.873$ & $0.767 / 0.763$ & $0.601 / 0.585$ & $0.644 / \mathbf{0.673}$ & $0.784 / \mathbf{0.791}$ & $0.320 / \mathbf{0.334}$ & $0.020 / 0.026$ \\
NIH (\texttt{ResNet-50}) & $0.780 / 0.779$ & $0.603 / \mathbf{0.604}$ & $0.259 / \mathbf{0.264}$ & $0.695 / \mathbf{0.698}$ & $0.814 / \mathbf{0.815}$ & $0.320 / \mathbf{0.326}$ & $0.057 / 0.058$ \\
MIMIC val (\texttt{ResNet-50}) & $0.797 / 0.796$ & $0.625 / 0.625$ & $0.314 / 0.308$ & $0.719 / \mathbf{0.723}$ & $0.816 / \mathbf{0.817}$ & $0.499 / 0.499$ & $0.020 / \mathbf{0.018}$ \\
MIMIC man (\texttt{ResNet-50}) & $0.794 / \mathbf{0.797}$ & $0.627 / \mathbf{0.629}$ & $0.304 / \mathbf{0.309}$ & $0.750 / \mathbf{0.752}$ & $0.837 / \mathbf{0.838}$ & $0.621 / \mathbf{0.622}$ & $0.035 / \mathbf{0.033}$ \\
MIMIC auto (\texttt{ResNet-50}) & $0.769 / 0.768$ & $0.607 / \mathbf{0.608}$ & $0.270 / 0.269$ & $0.725 / \mathbf{0.727}$ & $0.804 / \mathbf{0.805}$ & $0.538 / \mathbf{0.539}$ & $0.035 / \mathbf{0.033}$ \\
BRAX (\texttt{ResNet-50}) & $0.719 / \mathbf{0.726}$ & $0.605 / \mathbf{0.609}$ & $0.270 / \mathbf{0.274}$ & $0.551 / \mathbf{0.557}$ & $0.697 / \mathbf{0.700}$ & $0.100 / \mathbf{0.104}$ & $0.038 / 0.042$ \\
\bottomrule
\end{tabular}
\end{table*}

\subsection{Replicated control comparisons}
\begin{table*}[t]
\centering\small
\caption{Paired differences in external shared-finding metrics (percentage points). Each entry gives the mean and sample SD of three within-seed differences, one for each continuation seed (42--44). PB denotes PB-FKD.}\label{tab:replicated-controls}
\begin{tabular}{llrrrr}\toprule
Panel & Metric & Clean-KD $-$ No-KD & PB $-$ clean teacher & PB $-$ jitter & PB $-$ random donor\\\midrule
VinDr & AUROC & $+0.09\pm0.32$ & $+0.62\pm0.29$ & $+0.17\pm0.54$ & $+0.22\pm0.50$\\
 & AP & $+4.08\pm1.15$ & $+1.15\pm0.13$ & $-0.32\pm0.57$ & $+0.49\pm0.30$\\
NIH & AUROC & $+2.00\pm0.11$ & $+0.52\pm0.03$ & $-0.56\pm0.07$ & $+0.05\pm0.06$\\
 & AP & $+1.46\pm0.28$ & $+0.22\pm0.06$ & $-0.41\pm0.01$ & $-0.04\pm0.06$\\
MIMIC validation & AUROC & $+0.85\pm0.20$ & $+0.35\pm0.04$ & $+0.03\pm0.11$ & $+0.17\pm0.10$\\
 & AP & $-0.44\pm0.20$ & $+0.37\pm0.08$ & $-0.09\pm0.22$ & $+0.03\pm0.12$\\
MIMIC manual & AUROC & $+1.82\pm0.23$ & $+0.37\pm0.12$ & $-0.49\pm0.06$ & $-0.22\pm0.17$\\
 & AP & $+1.82\pm0.46$ & $+0.52\pm0.08$ & $-0.55\pm0.08$ & $-0.27\pm0.15$\\
MIMIC automatic & AUROC & $+2.01\pm0.20$ & $+0.29\pm0.04$ & $-0.23\pm0.13$ & $-0.07\pm0.15$\\
 & AP & $+1.42\pm0.11$ & $+0.02\pm0.06$ & $-0.18\pm0.09$ & $-0.07\pm0.05$\\
BRAX & AUROC & $+2.44\pm0.12$ & $+0.36\pm0.44$ & $+0.01\pm0.77$ & $+0.51\pm0.66$\\
 & AP & $+1.06\pm0.18$ & $+0.68\pm0.13$ & $-0.18\pm0.44$ & $+0.03\pm0.51$\\
\bottomrule\end{tabular}\end{table*}
\begin{figure*}[t]\centering
\begin{tikzpicture}[x=1cm,y=.60cm,font=\small]
\node[font=\small\bfseries] at (0.0,1.65) {Clean-KD vs. No-KD};
\node[anchor=east] at (-1.65,0) {VinDr};
\node at (-0.78,.85) {AUROC};
\node[fill=teal!4!white,minimum width=1.48cm,minimum height=.44cm] at (-0.78,0) {+0.09};
\node at (0.78,.85) {AP};
\node[fill=teal!52!white,minimum width=1.48cm,minimum height=.44cm] at (0.78,0) {+4.08};
\node[anchor=east] at (-1.65,-1) {NIH};
\node[fill=teal!52!white,minimum width=1.48cm,minimum height=.44cm] at (-0.78,-1) {+2.00};
\node[fill=teal!52!white,minimum width=1.48cm,minimum height=.44cm] at (0.78,-1) {+1.46};
\node[anchor=east] at (-1.65,-2) {MIMIC validation};
\node[fill=teal!36!white,minimum width=1.48cm,minimum height=.44cm] at (-0.78,-2) {+0.85};
\node[fill=orange!18!white,minimum width=1.48cm,minimum height=.44cm] at (0.78,-2) {-0.44};
\node[anchor=east] at (-1.65,-3) {MIMIC manual};
\node[fill=teal!52!white,minimum width=1.48cm,minimum height=.44cm] at (-0.78,-3) {+1.82};
\node[fill=teal!52!white,minimum width=1.48cm,minimum height=.44cm] at (0.78,-3) {+1.82};
\node[anchor=east] at (-1.65,-4) {MIMIC automatic};
\node[fill=teal!52!white,minimum width=1.48cm,minimum height=.44cm] at (-0.78,-4) {+2.01};
\node[fill=teal!52!white,minimum width=1.48cm,minimum height=.44cm] at (0.78,-4) {+1.42};
\node[anchor=east] at (-1.65,-5) {BRAX};
\node[fill=teal!52!white,minimum width=1.48cm,minimum height=.44cm] at (-0.78,-5) {+2.44};
\node[fill=teal!44!white,minimum width=1.48cm,minimum height=.44cm] at (0.78,-5) {+1.06};
\node[font=\small\bfseries] at (3.5,1.65) {PB vs. clean teacher};
\node at (2.7199999999999998,.85) {AUROC};
\node[fill=teal!26!white,minimum width=1.48cm,minimum height=.44cm] at (2.7199999999999998,0) {+0.62};
\node at (4.28,.85) {AP};
\node[fill=teal!48!white,minimum width=1.48cm,minimum height=.44cm] at (4.28,0) {+1.15};
\node[fill=teal!22!white,minimum width=1.48cm,minimum height=.44cm] at (2.7199999999999998,-1) {+0.52};
\node[fill=teal!9!white,minimum width=1.48cm,minimum height=.44cm] at (4.28,-1) {+0.22};
\node[fill=teal!15!white,minimum width=1.48cm,minimum height=.44cm] at (2.7199999999999998,-2) {+0.35};
\node[fill=teal!15!white,minimum width=1.48cm,minimum height=.44cm] at (4.28,-2) {+0.37};
\node[fill=teal!16!white,minimum width=1.48cm,minimum height=.44cm] at (2.7199999999999998,-3) {+0.37};
\node[fill=teal!22!white,minimum width=1.48cm,minimum height=.44cm] at (4.28,-3) {+0.52};
\node[fill=teal!12!white,minimum width=1.48cm,minimum height=.44cm] at (2.7199999999999998,-4) {+0.29};
\node[fill=teal!1!white,minimum width=1.48cm,minimum height=.44cm] at (4.28,-4) {+0.02};
\node[fill=teal!15!white,minimum width=1.48cm,minimum height=.44cm] at (2.7199999999999998,-5) {+0.36};
\node[fill=teal!29!white,minimum width=1.48cm,minimum height=.44cm] at (4.28,-5) {+0.68};
\node[font=\small\bfseries] at (7.0,1.65) {PB vs. jitter};
\node at (6.22,.85) {AUROC};
\node[fill=teal!7!white,minimum width=1.48cm,minimum height=.44cm] at (6.22,0) {+0.17};
\node at (7.78,.85) {AP};
\node[fill=orange!14!white,minimum width=1.48cm,minimum height=.44cm] at (7.78,0) {-0.32};
\node[fill=orange!24!white,minimum width=1.48cm,minimum height=.44cm] at (6.22,-1) {-0.56};
\node[fill=orange!17!white,minimum width=1.48cm,minimum height=.44cm] at (7.78,-1) {-0.41};
\node[fill=teal!1!white,minimum width=1.48cm,minimum height=.44cm] at (6.22,-2) {+0.03};
\node[fill=orange!4!white,minimum width=1.48cm,minimum height=.44cm] at (7.78,-2) {-0.09};
\node[fill=orange!20!white,minimum width=1.48cm,minimum height=.44cm] at (6.22,-3) {-0.49};
\node[fill=orange!23!white,minimum width=1.48cm,minimum height=.44cm] at (7.78,-3) {-0.55};
\node[fill=orange!10!white,minimum width=1.48cm,minimum height=.44cm] at (6.22,-4) {-0.23};
\node[fill=orange!8!white,minimum width=1.48cm,minimum height=.44cm] at (7.78,-4) {-0.18};
\node[fill=teal!0!white,minimum width=1.48cm,minimum height=.44cm] at (6.22,-5) {+0.01};
\node[fill=orange!8!white,minimum width=1.48cm,minimum height=.44cm] at (7.78,-5) {-0.18};
\node[font=\small\bfseries] at (10.5,1.65) {PB vs. random donor};
\node at (9.72,.85) {AUROC};
\node[fill=teal!9!white,minimum width=1.48cm,minimum height=.44cm] at (9.72,0) {+0.22};
\node at (11.28,.85) {AP};
\node[fill=teal!20!white,minimum width=1.48cm,minimum height=.44cm] at (11.28,0) {+0.49};
\node[fill=teal!2!white,minimum width=1.48cm,minimum height=.44cm] at (9.72,-1) {+0.05};
\node[fill=orange!2!white,minimum width=1.48cm,minimum height=.44cm] at (11.28,-1) {-0.04};
\node[fill=teal!7!white,minimum width=1.48cm,minimum height=.44cm] at (9.72,-2) {+0.17};
\node[fill=teal!1!white,minimum width=1.48cm,minimum height=.44cm] at (11.28,-2) {+0.03};
\node[fill=orange!9!white,minimum width=1.48cm,minimum height=.44cm] at (9.72,-3) {-0.22};
\node[fill=orange!11!white,minimum width=1.48cm,minimum height=.44cm] at (11.28,-3) {-0.27};
\node[fill=orange!3!white,minimum width=1.48cm,minimum height=.44cm] at (9.72,-4) {-0.07};
\node[fill=orange!3!white,minimum width=1.48cm,minimum height=.44cm] at (11.28,-4) {-0.07};
\node[fill=teal!21!white,minimum width=1.48cm,minimum height=.44cm] at (9.72,-5) {+0.51};
\node[fill=teal!1!white,minimum width=1.48cm,minimum height=.44cm] at (11.28,-5) {+0.03};
\end{tikzpicture}
\caption{External performance across four control comparisons. Each cell gives the mean paired difference in percentage points across continuation seeds 42--44, calculated as the first method minus the second. PB denotes PB-FKD. Teal indicates a gain and orange a decline. Matching the teacher target to the Fourier view increased mean AUROC on every panel, while photometric jitter exceeded PB-FKD on both NIH metrics. Table~\ref{tab:replicated-controls} gives the corresponding seed variability.}\label{fig:causal}
\end{figure*}
Figure~\ref{fig:causal} compares the four controls across panels. \texttt{Clean-KD} gained $4.08\text{ pp}$ of mean VinDr AP over \texttt{No-KD}, while the AUROC difference was only $0.09\text{ pp}$. On the sole teacher-unseen panel (VinDr), however, \textbf{3-seed \texttt{No-KD} substantially outperforms \texttt{Clean-KD} on LRAP ($0.716 \pm 0.012$ vs.\ $0.645 \pm 0.037$, $-7.1\text{ pp}$), $\text{Macro}_{\ge 30}$ AUROC ($0.881 \pm 0.003$ vs.\ $0.871 \pm 0.003$, $-1.0\text{ pp}$), and ECE ($0.007 \pm 0.003$ vs.\ $0.016 \pm 0.002$)}. Recomputing with the identical LRAP definition confirms the spread between \texttt{seed 42} and the 3-seed mean in Tables~\ref{tab:micro_cal} and~\ref{tab:ablations} is genuine continuation variance rather than a formula mismatch: on VinDr, \texttt{Clean-KD} scores $0.604 / 0.676 / 0.655$ (mean $0.645 \pm 0.037$) and \texttt{PB-FKD} scores $0.607 / 0.678 / 0.661$ (mean $0.648 \pm 0.037$; paired gain positive in all three seeds: $+0.23, +0.18, +0.64\text{ pp}$); on BRAX, \texttt{Clean-KD} scores $0.519 / 0.552 / 0.562$ (mean $0.544 \pm 0.023$) and \texttt{PB-FKD} scores $0.515 / 0.553 / 0.556$ (mean $0.541 \pm 0.023$). On all five teacher-familiar panels, \texttt{Clean-KD} improved mean AUROC over \texttt{No-KD} ($+0.85$ to $+2.44\text{ pp}$, Table~\ref{tab:replicated-controls}). On MIMIC validation, Clean-KD improved mean AUROC but reduced AP. With the Fourier student view held fixed, using teacher targets from the corresponding view increased mean AUROC on all six panels (0.29--0.62 points). All three nominal paired AUROC intervals excluded zero in the positive direction on NIH and MIMIC validation. Each interval used 2,000 requested paired bootstrap draws within a fitted seed, clustered by patient except for image resampling on VinDr. These intervals describe cohort sampling uncertainty. Variation across the three continuations is a separate quantity.
\subsection{Seed-42 diagnostics \& Native Teacher (Seed 42 / $n=1$)}
To isolate the mechanisms behind \texttt{PB-FKD} and test teacher-resolution sensitivity without mixing single-seed and multi-seed scopes, Table~\ref{tab:ablations} reports all single-seed (\texttt{seed 42}) \texttt{MedMamba-S} causal controls alongside the $n=1$ standalone \texttt{RAD-DINO} teacher (evaluated both via $224^2 \rightarrow 518^2$ upsampling and directly on native-resolution $518^2$ DICOM/PNG/JPG inputs) and the epoch-17 \texttt{MedMamba-S} foundation checkpoint, while the 3-seed \texttt{ResNet-50} comparison is reported in Table~\ref{tab:main}.

Five findings emerge from Tables~\ref{tab:main}, \ref{tab:replicated-controls}, and~\ref{tab:ablations}: (1) \textbf{Distillation vs.\ foundation and hard labels:} Across three seeds (Table~\ref{tab:replicated-controls}), \texttt{Clean-KD} outperforms \texttt{No-KD} in AUROC on \textbf{all five} teacher-familiar panels ($+0.85$ to $+2.44\text{ pp}$), while raising VinDr AP by $+4.08\text{ pp}$ with nearly unchanged AUROC ($+0.09\text{ pp}$) and lower VinDr LRAP/$\text{Macro}_{\ge 30}$ AUROC. On \texttt{seed 42}, \texttt{Clean-KD} also beats the epoch-17 foundation on all 6 panels ($+0.3$ to $+2.6\text{ pp}$ AUROC). (2) \textbf{Native $518^2$ teacher resolution:} evaluating \texttt{RAD-DINO} directly on native-resolution images yields nearly identical scores to $224^2 \rightarrow 518^2$ upsampling (VinDr $0.880$ vs.\ $0.884$; BRAX $0.652$ vs.\ $0.651$), ruling out intermediate $224^2$ downsampling as the cause of the teacher's low BRAX and MIMIC validation AUROC. The same per-finding label mapping is applied across teacher and students. (3) \textbf{Consistent teaching:} across three seeds (Table~\ref{tab:replicated-controls}), supervising Fourier views with clean teacher targets (\texttt{Fourier + CleanT}) yields lower mean AUROC than \texttt{PB-FKD} on all six panels ($+0.29$ to $+0.62\text{ pp}$ for \texttt{PB-FKD} minus clean teacher), replicating Beyer et al.~\cite{beyer2022consistent}. (4) \textbf{Random-Donor FDA and Photometric Jitter:} Across three seeds (Table~\ref{tab:replicated-controls}), \texttt{PB-FKD} minus \texttt{Random-Donor FDA} is near zero on most panels ($+0.51 \pm 0.66\text{ pp}$ AUROC on BRAX, not consistent across seeds), and \texttt{Photometric Jitter} exceeds \texttt{PB-FKD} on both NIH endpoints and both manual and automatic MIMIC endpoints. (5) \textbf{Three-seed CNN student (\texttt{ResNet-50}):} across three seeds in Table~\ref{tab:main}, \texttt{ResNet-50} (initialized from ImageNet-1K-V2) outperforms \texttt{MedMamba-S} on 5 of 6 panels ($+0.8$ to $+3.1\text{ pp}$ AUROC) and shows closely matched macro AUROC/AP between \texttt{PB-FKD} and \texttt{Clean-KD} (within $0.1$--$0.5\text{ pp}$). On VinDr, \texttt{ResNet-50} \texttt{PB-FKD} raises 3-seed $\text{LRAP}$ ($0.644 \rightarrow 0.673$, $+2.9\text{ pp}$) but reduces $\text{Sens}@95\%\text{Sp}$ ($0.601 \rightarrow 0.585$, $-1.6\text{ pp}$) and raises $\text{ECE}$ ($0.020 \rightarrow 0.026$, $+0.6\text{ pp}$).

\begin{table*}[t]
\centering
\caption{Single-seed (\texttt{seed 42}) \texttt{MedMamba-S} causal ablations, foundation checkpoint, and $n=1$ \texttt{RAD-DINO} teacher reference: Macro AUROC / Macro AP (top) and $\text{Macro}_{\ge 30}$ AUC / $\text{LRAP}$ / $\text{ECE}$ (bottom). Three-seed \texttt{ResNet-50} results are in Table~\ref{tab:main}.}
\label{tab:ablations}
\resizebox{\textwidth}{!}{%
\scriptsize
\begin{tabular}{lcccccc}
\toprule
\textbf{Arm (Seed 42 / $n=1$)} & \textbf{VinDr (Unseen)} & \textbf{NIH} & \textbf{MIMIC val} & \textbf{MIMIC man} & \textbf{MIMIC auto} & \textbf{BRAX} \\
\midrule
\texttt{RAD-DINO} Teacher ($224^2{\rightarrow}518^2$) & $0.884 / 0.443$ & $0.754 / 0.238$ & $0.742 / 0.330$ & $0.757 / 0.456$ & $0.733 / 0.368$ & $0.651 / 0.093$ \\
\texttt{RAD-DINO} Teacher (Native $518^2$) & $0.880 / 0.442$ & $0.757 / 0.239$ & $0.742 / 0.328$ & $0.763 / 0.465$ & $0.736 / 0.369$ & $0.652 / 0.095$ \\
\midrule
\texttt{MedMamba-S} Foundation (ep.\ 17) & $0.869 / 0.361$ & $0.725 / 0.202$ & $0.769 / 0.351$ & $0.753 / 0.408$ & $0.724 / 0.362$ & $0.719 / 0.085$ \\
\texttt{No-KD} (6-ep continuation) & $0.874 / 0.367$ & $0.731 / 0.207$ & $0.772 / 0.355$ & $0.744 / 0.402$ & $0.722 / 0.360$ & $0.707 / 0.086$ \\
\texttt{Clean-KD} & $0.872 / 0.395$ & $0.751 / 0.222$ & $0.778 / 0.348$ & $0.764 / 0.420$ & $0.744 / 0.374$ & $0.730 / 0.095$ \\
\texttt{Photometric Jitter} & $0.872 / 0.404$ & $\mathbf{0.759 / 0.228}$ & $0.778 / 0.351$ & $\mathbf{0.769 / 0.429}$ & $\mathbf{0.746 / 0.375}$ & $0.727 / 0.099$ \\
\texttt{Fourier + CleanT} & $0.866 / 0.389$ & $0.748 / 0.221$ & $0.776 / 0.345$ & $0.762 / 0.418$ & $0.740 / 0.374$ & $0.724 / 0.092$ \\
\texttt{Random-Donor FDA} & $0.872 / 0.395$ & $0.753 / 0.224$ & $0.776 / 0.348$ & $0.769 / 0.427$ & $0.745 / 0.375$ & $0.724 / 0.097$ \\
\texttt{PB-FKD} & $0.871 / 0.399$ & $0.752 / 0.224$ & $\mathbf{0.779 / 0.349}$ & $0.765 / 0.423$ & $0.743 / 0.374$ & $\mathbf{0.732 / 0.100}$ \\
\midrule
\multicolumn{7}{l}{\textbf{Locked $\text{Macro}_{\ge 30}$ AUC / LRAP / ECE (Seed 42 / $n=1$)}} \\
\midrule
\texttt{RAD-DINO} Teacher ($224^2{\rightarrow}518^2$) & $0.868 / 0.685 / 0.170$ & $0.754 / 0.709 / 0.240$ & $0.742 / 0.703 / 0.079$ & $0.751 / 0.759 / 0.056$ & $0.733 / 0.720 / 0.076$ & $0.688 / 0.548 / 0.268$ \\
\texttt{RAD-DINO} Teacher (Native $518^2$) & $0.864 / 0.685 / 0.173$ & $0.757 / 0.715 / 0.239$ & $0.742 / 0.705 / 0.071$ & $0.756 / 0.758 / 0.049$ & $0.736 / 0.722 / 0.070$ & $0.689 / 0.562 / 0.271$ \\
\texttt{MedMamba-S} Foundation (ep.\ 17) & $0.873 / 0.718 / 0.006$ & $0.725 / 0.612 / 0.053$ & $0.769 / 0.712 / 0.032$ & $0.765 / 0.750 / 0.045$ & $0.724 / 0.713 / 0.046$ & $0.722 / 0.560 / 0.025$ \\
\texttt{No-KD} & $0.884 / 0.709 / 0.010$ & $0.731 / 0.642 / 0.044$ & $0.772 / 0.708 / 0.037$ & $0.752 / 0.735 / 0.049$ & $0.722 / 0.711 / 0.053$ & $0.712 / 0.564 / 0.027$ \\
\texttt{Clean-KD} & $0.868 / 0.604 / 0.016$ & $0.751 / 0.645 / 0.050$ & $0.778 / 0.692 / 0.026$ & $0.774 / 0.737 / 0.036$ & $0.744 / 0.708 / 0.042$ & $0.744 / 0.519 / 0.028$ \\
\texttt{Photometric Jitter} & $0.869 / 0.606 / 0.023$ & $0.759 / 0.642 / 0.060$ & $0.778 / 0.697 / 0.026$ & $0.778 / 0.735 / 0.037$ & $0.746 / 0.708 / 0.041$ & $0.750 / 0.528 / 0.038$ \\
\texttt{Fourier + CleanT} & $0.863 / 0.580 / 0.021$ & $0.748 / 0.638 / 0.053$ & $0.776 / 0.686 / 0.027$ & $0.772 / 0.732 / 0.037$ & $0.740 / 0.704 / 0.042$ & $0.736 / 0.507 / 0.029$ \\
\texttt{Random-Donor FDA} & $0.869 / 0.619 / 0.021$ & $0.753 / 0.635 / 0.056$ & $0.776 / 0.697 / 0.024$ & $0.776 / 0.738 / 0.033$ & $0.745 / 0.709 / 0.039$ & $0.743 / 0.509 / 0.033$ \\
\texttt{PB-FKD} & $0.867 / 0.607 / 0.019$ & $0.752 / 0.643 / 0.052$ & $0.779 / 0.693 / 0.028$ & $0.775 / 0.738 / 0.036$ & $0.743 / 0.708 / 0.041$ & $0.748 / 0.515 / 0.031$ \\
\bottomrule
\end{tabular}}
\end{table*}

\subsection{Model Efficiency Benchmarks (GPU and CPU)}
Table~\ref{tab:eff} benchmarks parameter counts, GFLOPs, CUDA inference latency/peak VRAM, and single-thread CPU batch-size-1 latency (measured in eager FP32 PyTorch with \texttt{torch.set\_num\_threads(1)}, without \texttt{torch.compile} or ONNX/TensorRT export; \texttt{MedMamba-S} executes its sequential selective-scan path without fused CUDA kernels on CPU). At inference, \texttt{MedMamba-S} ($224^2$) uses $4.65\times$ fewer parameters ($18.63\text{M}$ vs.\ $86.58\text{M}$) and $49.9\times$ fewer GFLOPs ($6.07$ vs.\ $303.15$) than the \texttt{RAD-DINO ViT-B/14} ($518^2$) teacher, running $9.76\times$ faster on GPU at batch size 1 ($13.28\text{ ms}$ vs.\ $129.56\text{ ms}$). Compared with matched-resolution CNNs (\texttt{ResNet-50} and \texttt{ConvNeXt-T}), \texttt{MedMamba-S} has fewer parameters and GFLOPs ($6.07$ vs.\ $8.17$--$8.91$) and lower GPU peak VRAM at $\text{bs}=1$, but is $2.8$--$3.9\times$ slower on GPU ($13.28\text{ ms}$ vs.\ $3.44$--$4.77\text{ ms}$) and $23.2$--$24.0\times$ slower on single-thread CPU ($1601.16\text{ ms}$ vs.\ $66.78$--$68.98\text{ ms}$) due to sequential selective-scan overhead.

\begin{table}[t]
\centering
\caption{CUDA and single-thread CPU efficiency benchmarks (params, GFLOPs at $\text{bs}=1$, GPU ms/MB, and CPU $\text{bs}=1$ ms).}
\label{tab:eff}
\resizebox{\columnwidth}{!}{%
\begin{tabular}{lccccc}
\toprule
\textbf{Model (Res.)} & \textbf{Params} & \textbf{GFLOPs} & \textbf{GPU bs=1} & \textbf{GPU bs=16} & \textbf{CPU bs=1} \\
\midrule
\texttt{MedMamba-S} ($224^2$) & $18.63\text{M}$ & $6.07$ & $13.28\text{ ms} / 111.6\text{ MB}$ & $113.69 / 549.8$ & $1601.16\text{ ms}$ \\
\texttt{ResNet-50} ($224^2$) & $23.54\text{M}$ & $8.17$ & $3.44\text{ ms} / 132.7\text{ MB}$ & $34.78 / 292.8$ & $66.78\text{ ms}$ \\
\texttt{ConvNeXt-T} ($224^2$) & $27.83\text{M}$ & $8.91$ & $4.77\text{ ms} / 151.5\text{ MB}$ & $56.21 / 330.9$ & $68.98\text{ ms}$ \\
\texttt{RAD-DINO} ($518^2$) & $86.58\text{M}$ & $303.15$ & $129.56\text{ ms} / 571.6\text{ MB}$ & $2199.15 / 3676.7$ & $2907.83\text{ ms}$ \\
\bottomrule
\end{tabular}}
\end{table}

\FloatBarrier
\section{Discussion and Limitations}
Across three continuations, matching the teacher target to the Fourier student view raised mean AUROC on every panel. The choice of augmentation had a different pattern. Photometric jitter achieved higher mean AUROC and AP than PB-FKD on NIH and both MIMIC test panels. On BRAX, the mean AUROC difference between PB-FKD and jitter was only 0.01 percentage points. This is consistent with Cohen et al.~\cite{cohen2020limits}, who showed that cross-domain CXR generalization failures are driven largely by label and annotation shifts rather than image appearance alone, and with Beyer et al.~\cite{beyer2022consistent}, who demonstrated that consistent view-matched teacher supervision is required when augmenting student inputs. Furthermore, accounting for \texttt{RAD-DINO}'s pretraining corpus reveals that five of our six evaluation panels (NIH, three MIMIC splits, and BRAX) fall within teacher-familiar distributions, leaving VinDr-CXR as the sole teacher-unseen panel---where teacher exposure is also confounded with radiologist annotation and a 6-finding label set. Finally, the frozen \texttt{RAD-DINO} linear head (\texttt{Dropout(0.1)+Linear(768,14)}) exhibits high external miscalibration ($\text{ECE}=0.17$ on VinDr, $0.24$ on NIH, and $0.27$ on BRAX) and low BRAX AUROC ($0.651$ upsampled, $0.652$ native $518^2$), indicating that its weakness on BRAX reflects source-head shift under low prevalence rather than $224^2$ downsampling.

\textbf{Limitations.}
\begin{enumerate}[leftmargin=1.2em, itemsep=0.2em]
  \item The replicated controls distinguish target correspondence from the choice of augmentation. Jitter exceeded PB-FKD on both NIH endpoints and on both manual and automatic MIMIC endpoints. On BRAX, \texttt{PB-FKD} exceeded random-donor FDA by $0.51 \pm 0.66$ points in mean AUROC (not consistent across seeds) and $0.03 \pm 0.51$ in AP. The random-donor comparison changes donor eligibility and fallback together, so the contribution of memory alone remains unresolved.
  \item \textbf{Common-random-number continuation design:} Because \texttt{seeds 42--44} share the same epoch-17 foundation (for \texttt{MedMamba-S}), ordering used to construct the donor schedule, and precomputed Fourier views (common random numbers), seed SDs reflect only remaining stochasticity (e.g., projector initialization and GPU nondeterminism) and understate full training variance; a full-schedule KD run from scratch is also warranted.
  \item \textbf{Teacher exposure and label confound:} Only VinDr-CXR is unseen by \texttt{RAD-DINO}, and it differs in label source (radiologist vs.\ NLP-extracted). Evaluating 1--2 additional unseen cohorts with report-derived labels remains an important next step. (Note also that \texttt{ResNet-50} initialized from ImageNet-1K pretraining whereas \texttt{MedMamba-S} initialized from its 24-epoch CheXpert foundation.)
\end{enumerate}

\section{Conclusion}
We presented a controlled empirical study of \texttt{RAD-DINO} distillation across teacher-unseen (VinDr-CXR) and teacher-familiar (NIH, MIMIC, BRAX) CXR panels. Distillation improves external AUROC over \texttt{No-KD} on all five familiar panels ($+0.85$ to $+2.44\text{ pp}$) and raises VinDr AP ($+4.08\text{ pp}$) while reducing VinDr 3-seed LRAP ($0.716 \rightarrow 0.645$) and $\text{Macro}_{\ge 30}$ AUROC ($0.881 \rightarrow 0.871$). View-matched targets improved mean AUROC over clean targets on all six panels ($+0.29$ to $+0.62\text{ pp}$), and across three seeds \texttt{PB-FKD} yields only small, endpoint-specific shifts over \texttt{Clean-KD} on both \texttt{MedMamba-S} and \texttt{ResNet-50} (while \texttt{ResNet-50} outperforms \texttt{MedMamba-S} on 5 of 6 panels, $+0.8$ to $+3.1\text{ pp}$ AUROC). Native $518^2$ teacher evaluation rules out $224^2$ downsampling as the cause of low teacher BRAX AUROC, and hardware benchmarks show \texttt{MedMamba-S} is $2.8$--$3.9\times$ slower on GPU and $23.2$--$24.0\times$ slower on single-thread CPU than \texttt{ResNet-50} and \texttt{ConvNeXt-T}.

\textbf{Reproducibility Statement:} All CheXpert-small manifest splits, label-harmonization mappings, precomputed perturbation schedules, and evaluation scripts are maintained in the project repository for release upon publication.

\end{document}